\documentclass[11pt,a4paper]{article}

\usepackage[utf8]{inputenc}
\usepackage[T1]{fontenc}
\usepackage{lmodern}
\usepackage[margin=2.5cm]{geometry}
\usepackage{graphicx}
\usepackage{booktabs}
\usepackage{xcolor}
\usepackage{caption}
\usepackage{float}
\usepackage{listings}
\usepackage{tikz}
\usepackage{hyperref}
\hypersetup{colorlinks=true, urlcolor=blue, linkcolor=black, citecolor=black}

\newcommand{\appname}{Video Polygon Annotator}
\newcommand{\appshort}{VPA}

\newcommand{\panel}[2]{%
  \begin{minipage}[t]{0.32\textwidth}
    \centering
    \IfFileExists{#1}{%
      \includegraphics[width=\linewidth]{#1}%
    }{%
      \fbox{\parbox[c][3.6cm][c]{0.88\linewidth}{\centering\small
        \textcolor{black!60}{Placeholder\\\texttt{\detokenize{#1}}}}}%
    }\\[2pt]
    {\small #2}
  \end{minipage}%
}

\title{\textbf{\appname{}\\
A Tool for Key-Frame Polygon Annotation of Video}}

\author{
  Anubhab Maity, Sushmita Mitra\\
  Machine Intelligence Unit, Indian Statistical Institute, Kolkata, India
}
\date{Software version 1.1.0}

\begin{document}
\maketitle

\begin{abstract}
The Video Polygon Annotator (VPA) provides a desktop application for manual polygon-based video annotation. Users can draw polygons around regions of interest on selected key frames, and VPA generates binary masks and an annotated video from their annotations. The application stores polygon coordinates in JSON files and saves binary masks as PNG images. It runs on Windows without requiring users to install Python and supports annotation tasks across different research domains. This paper presents the annotation workflow, installation procedure, application outputs, current features, and scope for future development.
\end{abstract}


\section{Introduction}
\label{sec:intro}

Researchers annotate images and videos manually to prepare training and testing data for segmentation models. Video annotation requires them to outline target objects across multiple frames. However, annotating every frame takes considerable time and effort. For example, a 60-second video recorded at 30 frames per second contains 1,800 frames. Annotators can reduce this workload by selecting every 25th frame, which gives them approximately 72 frames to annotate. This approach requires a tool that allows users to navigate between selected frames, draw and modify polygon boundaries, correct errors, and export binary masks.

Several existing tools support image and video annotation. LabelMe \cite{russell2008labelme} provides a web-based interface that allows users to draw polygons on individual images. CVAT \cite{cvat2020} enables teams to annotate images and videos through a server-based platform.
3D Slicer \cite{fedorov2012slicer} is a general platform for medical volumes.
Promptable models such as the Segment Anything Model \cite{kirillov2023sam} can propose masks, but the annotator still has to check them.

Many laboratories and hospitals rely on shared computers or systems that operate without internet access. Their videos often hold data that must stay on the machine due to privacy reason. For this setting, we present the \appname{} (\appshort{}).
It serves one user on one computer, with one class, sparse key frames and binary mask export.
We first used it on nailfold capillaroscopy videos.

\begin{figure}[t]
\centering
\panel{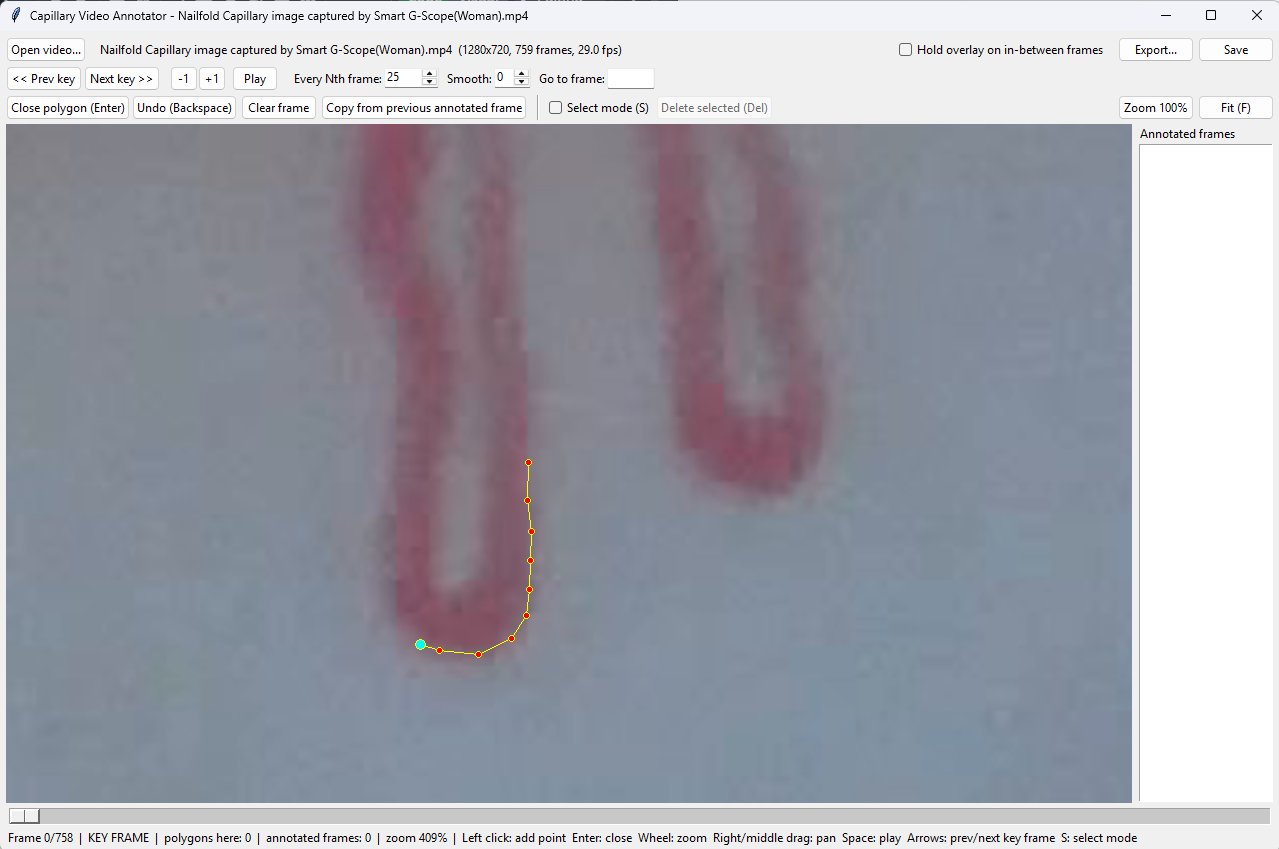}{(a) Drawing a polygon.}\hfill
\panel{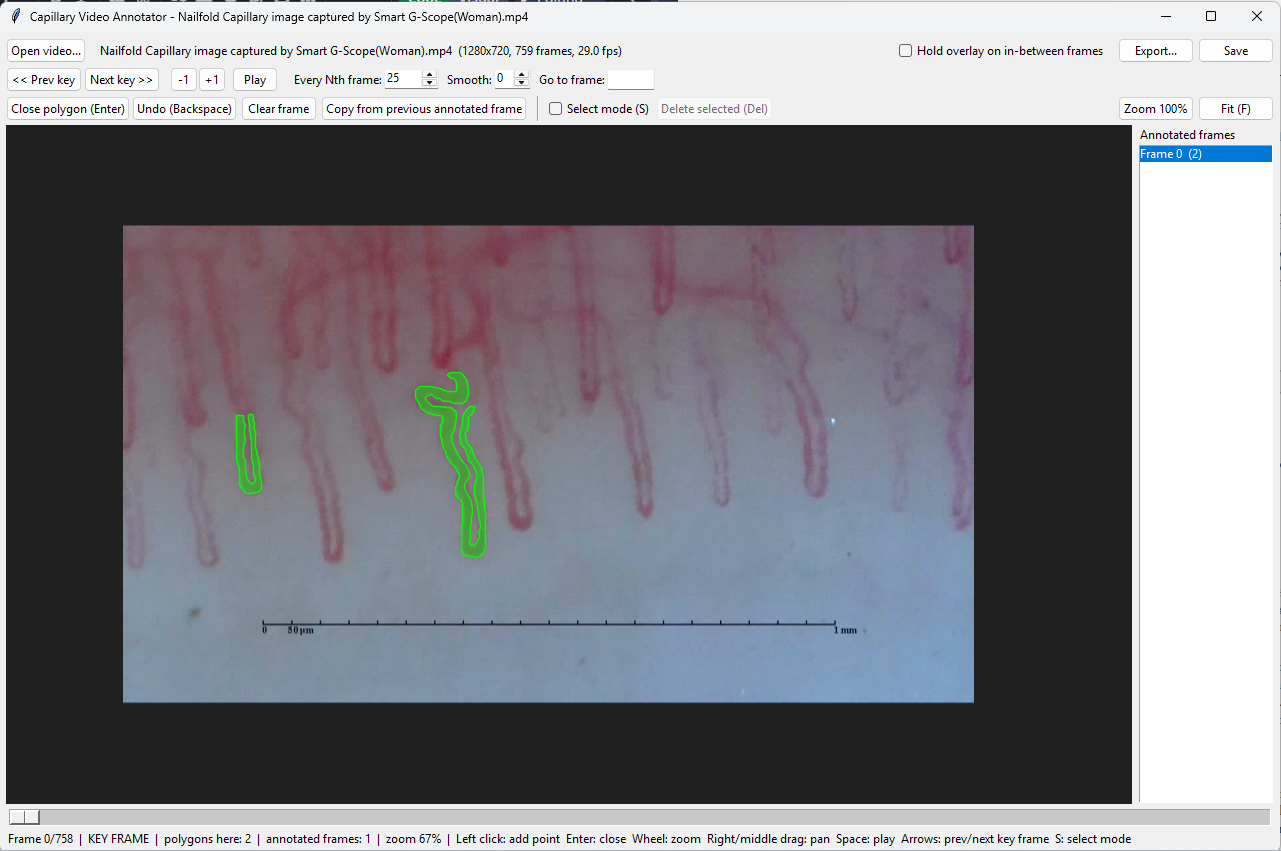}{(b) Selecting a polygon.}\hfill
\panel{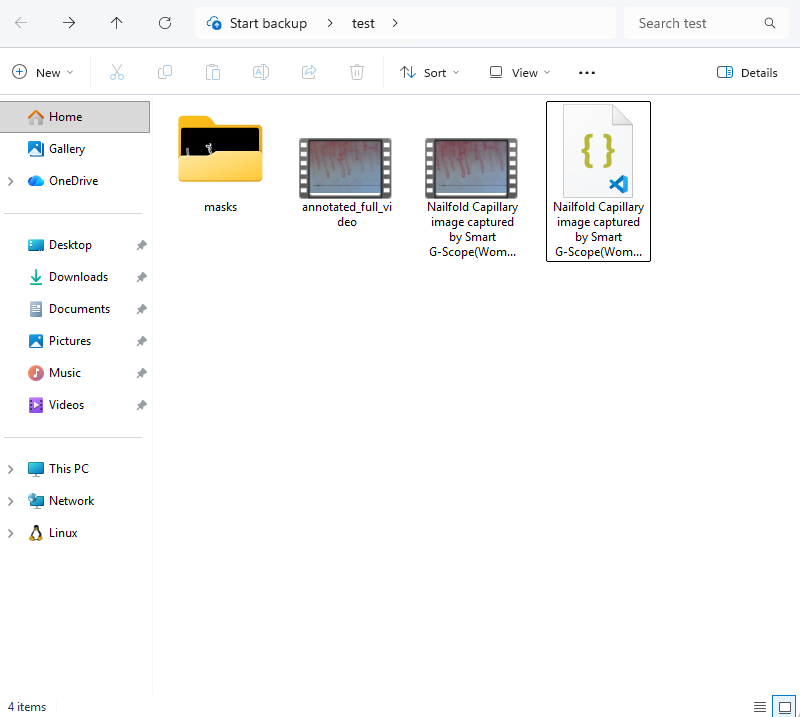}{(c) Export folder.}
\caption{Screenshots of \appshort{}. (a) The annotator draws a polygon. The first point is cyan and later points are red.
(b) In select mode, the chosen polygon gets an orange outline and white corner squares.
(c) The export folder holds the annotated video and one binary mask for each annotated frame.}
\label{fig:ui}
\end{figure}

This paper is organised as follows.
Figure~\ref{fig:ui} shows the interface of the program.
Section~\ref{sec:video} describes how an annotator marks video.
Section~\ref{sec:design} gives a short overview of the software.
Section~\ref{sec:impact} discusses its use in research and industry.
Section~\ref{sec:manual} is the user manual.
Section~\ref{sec:summary} gives the summary and future development.

\section{Video Annotation}
\label{sec:video}

\subsection{Drawing and navigation}
The annotator clicks on the frame to place the corners of a polygon.
Enter, the C key, or a click near the first corner closes the polygon.
A frame can hold many polygons, and all polygons share one class.
The program stores positions in the pixel units of the original frame.
Zooming (5\% to 4000\%) and panning therefore do not change the stored polygons.

\begin{figure}[t]
\centering
\begin{tikzpicture}
  \foreach \i in {0,...,29}{
    \pgfmathtruncatemacro{\iskey}{ifthenelse(mod(\i,10)==0,1,0)}
    \ifnum\iskey=1
      \filldraw[fill=green!35,draw=black] (\i*0.5,0) rectangle ++(0.4,0.6);
    \else
      \draw[fill=black!6,draw=black!50] (\i*0.5,0) rectangle ++(0.4,0.6);
    \fi
  }
  \node[font=\scriptsize] at (0.2,-0.35) {frame 0};
  \node[font=\scriptsize] at (5.2,-0.35) {frame 10};
  \node[font=\scriptsize] at (10.2,-0.35) {frame 20};
  \node[font=\scriptsize,above] at (0.2,0.7) {key frame};
  \node[font=\scriptsize,above] at (5.2,0.7) {key frame};
  \node[font=\scriptsize,above] at (10.2,0.7) {key frame};
  \draw[->,thick] (0.45,1.45) to[bend left=18] node[above,font=\scriptsize]{Next key} (4.95,1.45);
  \draw[<->] (0.2,-0.9) -- (4.9,-0.9) node[midway,below,font=\scriptsize]{hold overlay shows the key-frame marks here};
\end{tikzpicture}
\caption{The key-frame idea, drawn with a step  size (Ex: 10 for clarity). Green frames carry polygons.
Hold overlay repeats the last annotation on the frames in between.}
\label{fig:keyframes}
\end{figure}
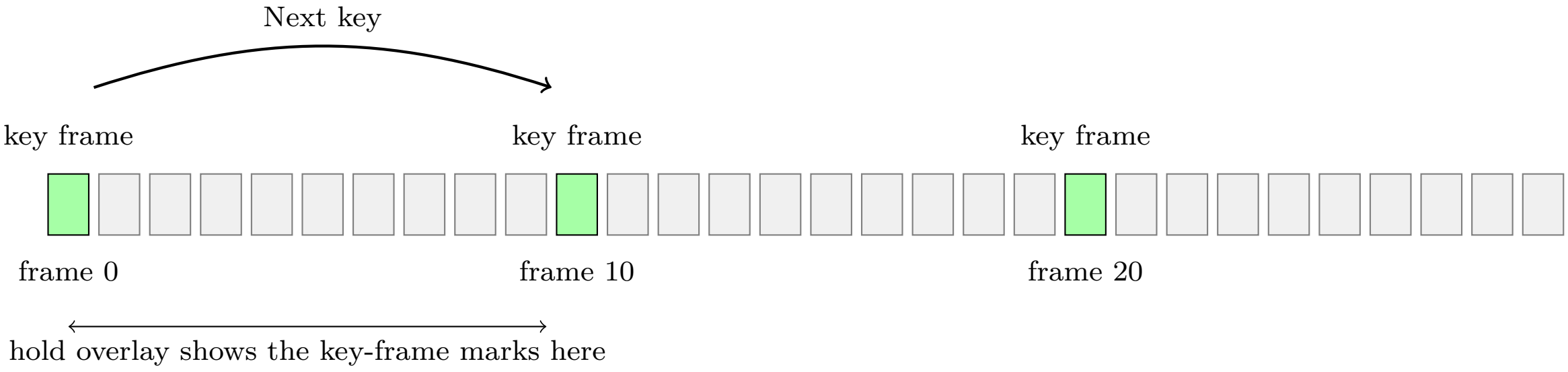

The annotator sets a step, and the default is 25.
The arrow keys then jump between key frames, such as frames 0, 25 and 50.
The step only guides navigation and the annotator can mark any frame.
A slider, a \emph{Go to frame} box, single-frame buttons, playback and a list of annotated frames give other ways to move through the video.
Figure~\ref{fig:keyframes} shows the idea.

\subsection{Reducing effort and editing}
The \textbf{Copy from previous annotated frame} option copies the nearest earlier annotation onto the current frame, allowing the annotator to modify the copied polygons. The \textbf{Hold overlay} option displays the most recent annotation over subsequent frames, helping the annotator identify where the polygons no longer match the target regions. VPA does not perform automatic polygon tracking or interpolation.

VPA provides three methods for correcting annotation errors. The Backspace key or Ctrl+Z shortcut removes the last point or polygon. The \textbf{Clear frame} option removes all polygons from the current frame. In \textbf{select mode}, the annotator clicks a polygon to select it and presses Delete to remove it. When polygons overlap, VPA selects the smallest polygon first, allowing the annotator to access inner shapes.

\subsection{Output files}
The \texttt{masks/} folder stores a separate PNG file for each annotated frame. VPA names each file \texttt{frame\_XXXXXX.png}, using the corresponding frame index, starting from zero.
Pixels inside a polygon have the value 255, and all other pixels have the value 0.
The file \texttt{annotated\_full\_video.mp4} holds all frames with the overlay.
It keeps the original size and frame rate and has no audio.
Frames without annotations get no mask, even when hold overlay is on.

The program also saves every edit in \texttt{<video>\_annotations.json}, next to the video.
The file stores polygons in the pixel units of the original frame:
\begin{lstlisting}
{
  "video": "sample.mp4",
  "width": 1920, "height": 1080,
  "step": 25, "smooth": 2,
  "annotations": {
    "0":  [ [[x1, y1], [x2, y2], [x3, y3]] ],
    "25": [ [[x1, y1], ...], [[x1, y1], ...] ]
  }
}
\end{lstlisting}
VPA uses each frame index as a key and stores the corresponding polygon list as its value. When the annotator reopens the same video, VPA loads the saved annotation file. If the video dimensions do not match the saved data, VPA rejects the file and displays a warning.

\section{Software Design}
\label{sec:design}

The \appname{} uses a single Python program with a standard Tkinter interface. Its interface includes a toolbar, video canvas, annotated-frame list, slider, and status bar. The program uses OpenCV \cite{bradski2000opencv}, NumPy \cite{harris2020numpy}, and Pillow to process videos, draw polygons, and display images. We designed the application with a focused set of features that supports key-frame annotation through a single annotation class, polygon shape, and essential editing functions. We package the complete application and its dependencies into a single Windows installer. Users can run the application without installing Python or accessing the internet. We distribute the installer, user manual, checksum, and change log through a private Google Drive folder.

\section{Impact on Academia and Industry}
\label{sec:impact}

\appshort{} supports projects that require polygon masks for video analysis. Researchers can use the generated masks for model training, performance evaluation and quantitative analysis. The application supports different research areas, including medical imaging, microscopy, behavioural studies and industrial inspection. Its domain-independent design allows users to follow the same annotation workflow across these applications. Users can run the tool offline on a single computer and store all annotation data locally. This approach keeps sensitive video data on the local machine.

\section{User Manual}
\label{sec:manual}

\subsection{System requirements}
The program runs on a 64-bit Windows 10 or Windows 11 computer.
We recommend at least 4~GB of memory, and 8~GB for high-resolution video.
The installation needs a few hundred megabytes of free disk space, and the exported video and masks need more. It reads MP4, AVI, MOV and MKV files, and some codecs may not open.

\subsection{Installation}
\label{sec:install}
Follow these steps on a Windows computer.
\begin{enumerate}
  \item Open \url{https://drive.google.com/drive/folders/1hhOWt8yhCKSLLbYujEtKrFI7q4Rnc6Um?usp=sharing}. Click \emph{Request access} and give your name, institute and intended use.
  \item After approval, download the installer and the user manual.
  \item Double-click the installer.
  \item Windows may show ``Windows protected your PC'', because the installer has no code signature. Click \emph{More info}, then \emph{Run anyway}.
  \item Follow the installer window. Choose a desktop shortcut if you want one.
  \item Click \emph{Finish}. Start the program from the Start menu.
\end{enumerate}
To update, download the newest installer from the same folder and run it.

\subsection{Uninstallation}
Follow these steps to remove the program.
\begin{enumerate}
  \item Close the program.
  \item Open Windows \emph{Settings}, then \emph{Apps}, then \emph{Installed apps}.
  \item Find \appname{} in the list. Click the three dots (or select the entry), then click \emph{Uninstall}.
  \item Confirm, and wait until the uninstaller finishes.
\end{enumerate}
You can also open the Start menu, find the \appname{} folder, and click its uninstall entry.
The uninstaller removes the program files and the shortcuts.
It does not touch your videos, your annotation files or your exported folders.
Delete those files by hand if you no longer need them.

\subsection{Quick start}
Click \emph{Open video\dots} and choose an MP4, AVI, MOV or MKV file.
If you annotated the video before, the program loads the saved polygons.
Set \emph{Every Nth frame}. With 25, the key frames are 0, 25, 50 and so on.
Set \emph{Smooth} to 0 for sharp corners, or to 1 or 2 for rounded outlines.
Click around an object to place points.
Close the polygon with Enter, with C, or with a click on the first (cyan) point.
Press the Right arrow to go to the next key frame.
When you finish, click \emph{Export\dots} and choose a folder.
Use an empty folder, because the program overwrites files with the same names.
The program does not respond until the export ends.

\subsection{Editing and navigation}
To draw several objects on one frame, close one polygon and start the next.
Backspace removes the last point, or the last closed polygon if none is open.
Esc cancels the polygon you are drawing.
\emph{Clear frame} removes all polygons on the frame, and you cannot undo it.
To delete one polygon, press S for select mode, click the polygon (it turns orange), and press Delete.
Press S again to return to drawing.
\emph{Copy from previous annotated frame} replaces the marks on the current frame with the nearest earlier annotation.
The mouse wheel zooms at the cursor, and the right or middle button pans.
F fits the frame to the window.
Zoom in before you click on small objects, because this gives more precise points.

\emph{Prev key} and \emph{Next key}, or the arrow keys, move between key frames.
\emph{-1} and \emph{+1}, or comma and period, move by one frame.
The slider, the \emph{Go to frame} box and the \emph{Annotated frames} list jump to other frames.
Space plays and pauses the video.
When you tick \emph{Hold overlay on in-between frames}, the latest annotation shows on the following frames and in the exported video.
The program makes no masks for those frames.

\subsection{Saving and troubleshooting}
The program saves \texttt{<video>\_annotations.json} next to the video after every edit.
Save and Ctrl+S also write it.
This file holds the only copy of your polygons, so keep it with the video.
If the message ``Cannot open this video'' appears, convert the video to MP4.
If the message ``Saved annotations have a different video size'' appears, the JSON file belongs to another video with the same name.
Move or rename that file.
If the exported video does not play in a browser, open it in VLC or Windows Media Player.
If a shortcut does nothing, click the video area first and turn Caps Lock off.

\subsection{Keyboard and mouse shortcuts}
\begin{table}[H]
\centering
\begin{tabular}{@{}lp{0.58\textwidth}@{}}
\toprule
Input & Action \\
\midrule
Left click & Add a point (draw mode); pick a polygon (select mode) \\
Click first point; Enter; C & Close polygon \\
S & Switch between draw mode and select mode \\
Delete & Delete the selected polygon \\
Backspace; Ctrl+Z & Undo \\
Esc & Cancel polygon in progress; clear selection in select mode \\
Right arrow; Left arrow & Next; previous key frame \\
Period; comma & Next; previous frame \\
Space & Play or pause \\
F & Fit frame to window \\
Mouse wheel & Zoom at cursor \\
Right or middle drag & Pan \\
Ctrl+O; Ctrl+S & Open video; save \\
\bottomrule
\end{tabular}
\caption{Shortcuts.}
\end{table}

\section{Summary and Future Development}
\label{sec:summary}

\subsection{Summary}
We described the \appname{}, a desktop tool for key-frame polygon annotation of video.
It exports binary masks and an annotated video.
It runs offline on Windows and uses open file formats.
It supports one class, polygon shapes and a single user.

\subsection{Limitations}
The program supports one class and polygons only.
It has no brush, no holes and no label names.
It does not track or interpolate polygons between key frames.
The annotator cannot reshape a closed polygon and must redraw it.
Undo does not cover \emph{Clear frame}, \emph{Copy from previous} or a deleted selection, and the program has no redo.
The exported video has no audio and uses the MP4V codec.
The annotator cannot cancel an export, and seeking may be inexact in videos with a variable frame rate.
The installer exists for Windows only, and the program cannot merge the work of several annotators.
We did not run a user study.
The program is a research tool, and we have not validated it for clinical use.

\subsection{Planned development}
We plan the following work, in rough order of priority.
We will add tracking to predict polygons between key frames, and model-assisted proposals.
We will support several classes and editing of single corners.
We will add undo and redo for all actions.
We will add export formats such as COCO, keep the audio and run export in the background with a cancel button.
We will add a way to review and merge the work of several annotators.
We will build installers for Linux and macOS and a code-signed Windows installer.
We will run a timed study with human annotators.



\end{document}